# Collision Avoidance Driving Behavior Reference Models (CA-DBRMs): An emerging safety tool for ADS researchers, developers and regulators

**Johan Engström*, Waymo LLC; Gustav Markkula, Leeds University; Amitai Bin-Nun, Waymo LLC; Adrian Zlocki, fka; Riccardo Donà, Joint Research Centre for the European Commission; Sou Kitajima, JARI; Hiroki Nakamura, JARI; Lukas Brostek, cogniBIT**

* Corresponding author: jengstrom@waymo.com

### Abstract

This chapter summarizes the findings from a breakout session at the 2026 Automated Transportation Symposium (ATS 2026) on collision avoidance driver behavior reference models (CA-DBRMs). CA-DBRMs can be seen as a way to operationalize the notion of the level of safety of a competent and careful human driver, as used in the UNECE ADS Global Technical Regulation for ADS, and there is recent convergence around the idea of using CA-DBRMs to define preventable boundaries in scenario-based collision avoidance testing. The DBRM research field is relatively new, has grown rapidly, and there is still significant diversity in the approaches adopted for model development and validation. While CA-DBRMs hold great promise as a tool for ADS safety evaluation, focused research efforts as well as consensus-building initiatives like the 2026 ATS CA-DBRM breakout session are needed to bring the field to a more mature state.

## Keywords

### 1 Introduction

This chapter summarizes the findings from a breakout session at the 2026 Automated Transportation Symposium (ATS 2026) on collision avoidance driver behavior reference models (CA-DBRMs). The concept of a DBRM generally refers to a model of driving behavior that is used as a benchmark against which the performance of an automated driving system (ADS) can be evaluated. DBRMs may include both models intended to represent human drivers and models based on criteria not related to human driving. Most existing DBRMs are in the former category. Examples include the JAMA Careful and Competent Driver Model (CCDM, [1, 26]), the Fuzzy Safety Driver Model (FSM, [2, 3]), BMW’s Stochastic Cognitive Model (SCM, [4-6], the Non-impaired driver with their Eyes ON the conflict (NIEON) model by Waymo [7], the Waymo Reference Driver [8], cogniBOT [9-11], the fractional collision model by Nuro [12] and the merging model by Wang et al. [13].

A common type of non-human-based DBRMs is safety envelope models defining sufficient safety margins based on reasonable kinematic assumptions of the future behavior of other road users, for example the Responsibility-Sensitive Safety (RSS) model [14], and models based on reachable sets [15, 16, 17]. A methodology for defining reasonable assumptions of other road users in such models is outlined in IEEE p2846 [18]. Non-human DBRMs may also include state-of-the art ADS technology as benchmarks or models based on road rules (e.g., [19]).

DBRMs may also vary on other dimensions such as whether they are primarily intended to represent driving behavior in traffic conflicts (collision avoidance) or in pre-conflict, nominal, driving (conflict avoidance). This chapter focuses specifically on the sub-class of Collision Avoidance (CA-) DBRMs which includes models representing collision avoidance behavior, such as evasive braking and steering, in response to traffic conflicts.

For CA-DBRMs, another key distinction concerns whether a model is intended to represent a human driver in the initiator or the responder roles in a traffic conflict. As defined by Scanlon et al. [20, 21], the initiator is the agent that first initiates a surprising action that leads to a conflict, and the responder is the agent that responds to this action. As reviewed below, the great majority of existing CA-DBRM models represent drivers in the responder role and this is also the focus of this chapter. One example of work towards a CA-DBRM representing a driver in the initiator role is described in Kitajima et al. [1] based on the idea that an initiator reference model should select actions (e.g., lane changes) that account for the behavior of the minimum standard of an “incompetent and careless driver” (operationalized as the worst performing 5th percentile of a responder population). Another example of a model that can be considered an initiator CA-DBRM is the surprise model by Dinparastdjadid et al. [22], which quantifies the surprise (unpredictability) of the actions of the initiator, from the responder’s perspective.

CA-DBRMs may be used for different purposes. Two main use cases are (1) verification of collision avoidance behavior requirements and (2) safety impact analysis. In the former use case, the goal is to verify whether the ADS meets certain behavior requirements and the role of the DBRM is to operationalize these requirements, for example in terms of the performance of a careful and competent human driver or a physically defined safety envelope. This is the application of DBRMs typically considered in homologation and regulation (e.g., UNECE R157). By contrast, in safety impact analysis the DBRM is used to establish a reference collision-, injury-, or fatality outcome risk level in a set of scenarios, against which the outcome risk level of the ADS (when applied in the same set of scenarios) can be compared, and potentially scaled up to safety impacts at the national/regional level (e.g., [23]). This chapter focuses on the former use case, i.e., using CA-DBRMs for ADS behavior verification.

Since DBRM is a relatively new concept, there is still a general lack of consensus regarding how it should be conceptualized and how DBRMs can be used in the context of ADS development and testing. To address this situation, ongoing standardisation in SAE J3330 [24] aims to develop a shared language for DBRMs. In line with this goal, the objectives of the CA-DBRM breakout session at ATS 2026 were to (1) review the current state-of-the-art of CA-DBRMs, (2) share how CA-DBRMs are currently being used in ADS development and testing AVs, and (3) discuss the current and future use of CA-DBRMs in ADS regulation. The breakout session included speakers from industry, academia, and ADS regulators, each providing their perspective on the topic. This chapter summarizes the key findings from the session.

## 2 Current CA-DBRM state of the art

Figure 1 shows a list of CA-DBRMs described in current literature. This list may not be fully complete, but is indicative of the approximate number of currently existing models, and the current state of the art in scenario coverage and modelling approaches.

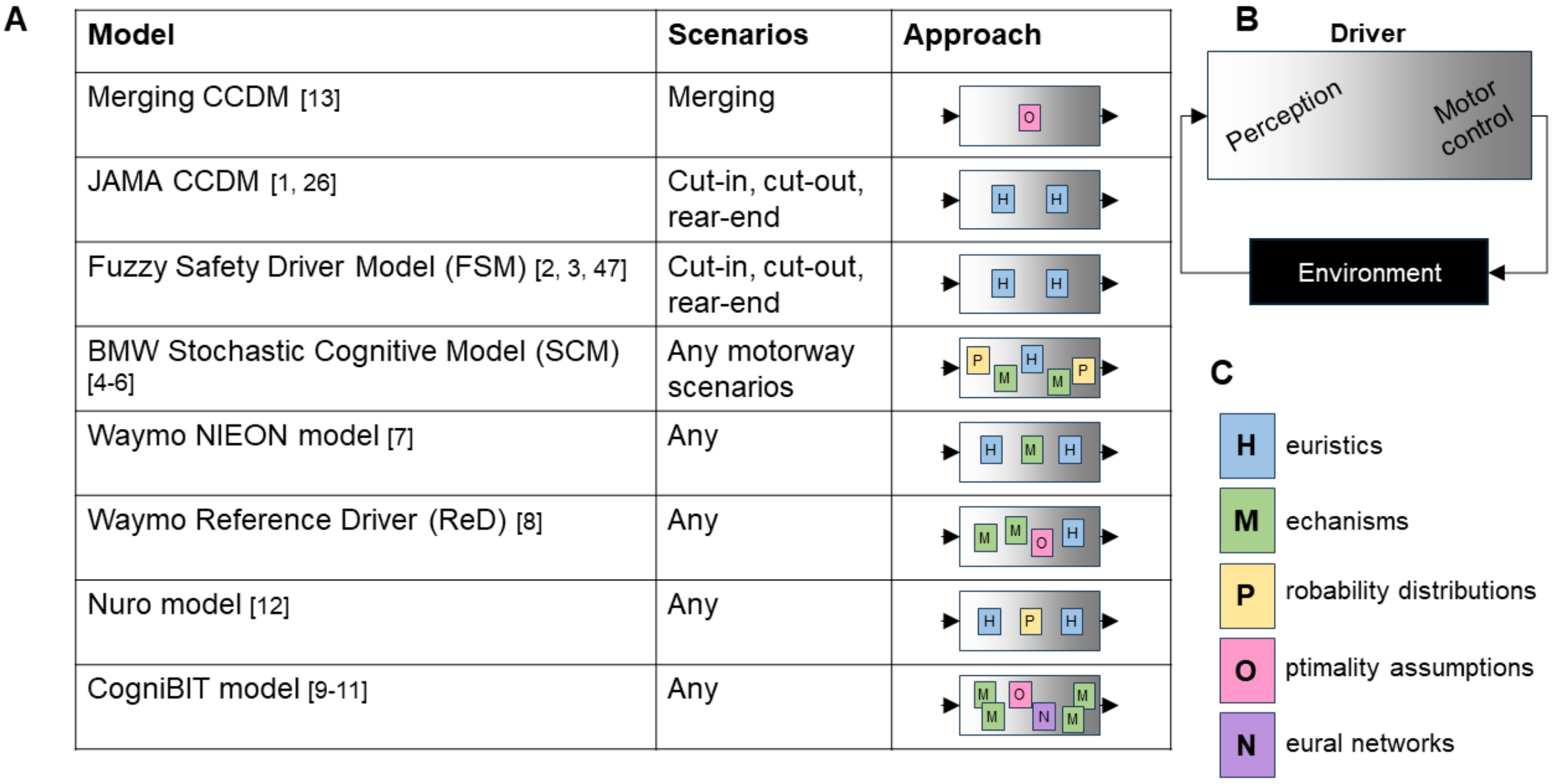

| Model | Scenarios | Approach |
| --- | --- | --- |
| Merging CCDM [13] | Merging | O |
| JAMA CCDM [1, 26] | Cut-in, cut-out, rear-end | H H |
| Fuzzy Safety Driver Model (FSM) [2, 3, 47] | Cut-in, cut-out, rear-end | H H |
| BMW Stochastic Cognitive Model (SCM) [4-6] | Any motorway scenarios | P M H M P |
| Waymo NIEON model [7] | Any | H M H |
| Waymo Reference Driver (ReD) [8] | Any | M M O H |
| Nuro model [12] | Any | H P H |
| CogniBIT model [9-11] | Any | M M O N M M |

**Figure 1.** (A) The currently existing CA-DBRMs covered in this paper, with scenario coverage and schematic illustration of modelling approach. These illustrations are intended to give an approximate impression of the approach and complexity of the different models, not the exact number of each type of model component. (B) Typical high-level structure of a CA-DBRM. (C) Legend for the model building blocks in the modelling approach illustrations in A.

With regards to scenario coverage, as can be seen in Figure 1A, different CA-DBRMs have been developed with different sets of scenarios in mind. This ranges from a pure focus on merging scenarios only [13], to a focus on cut-in, cut-out, and rear-end scenarios in the JAMA CCDM [1, 26] and FSM models [2, 3], to any motorway scenario in BMW’s SCM [4-6], up to any traffic scenarios in the models by Waymo [7-8], Nuro [12], and CogniBIT [9-11].

Figure 1A also provides schematic illustrations of the modelling approaches taken in these existing CA-DBRMs, further explained in Figure 1C. As can be seen, also here there is considerable diversity. All of the models except arguably [13] use heuristic modelling components to some extent. By heuristic components we here mean mathematical relationships that are formulated based on observed patterns in human driving data. Several of the models also use probability distributions estimated from human data [4-6, 12]. Several of the models use model components with mechanistic assumptions adopted from cognitive science [4-6, 7-8, 9-11], and a couple use optimality assumptions, i.e., they assume that the human driver maximises reward [13] or minimises free energy [8]. The CogniBIT model [9-11] is a closed-source model which uses a combination of technical approaches. It is designed for a wide range of traffic situations, not limited to collision avoidance. The model represents known mechanisms of the sensorimotor processing chain, beginning with visual perception and gaze control and extending to motor actuation, within a cognitive architecture.

One key takeaway from the overview provided above is the diversity in modelling approaches: No two models reviewed above take the same exact approach, so there is clearly no consensus on how to model collision avoidance behaviour for CA-DBRMs. A second high-level takeaway is that, to date, none of these models rely heavily on data-driven neural networks. Among the reviewed models, only the cogniBIT model [9-11] incorporates neural network components, while the published versions of the other models do not. This is presumably due to both (1) the scarcity of data on near-crash human driver behavior, making data-driven modeling difficult and (2) a desire to have fully explainable CA-DBRMs. A third takeaway is that this research area is relatively small so far, but has also grown rapidly; almost all of the reviewed papers are from 2024 or later. A fourth takeaway is that all of the models reviewed above represent human references, i.e., so far there seem to be no examples in the literature of CA-DBRMs representing a non-human reference, while there are several examples of non-human-based DBRMs with a broader scope including, for example safety envelope models [14-17], the machine learning (neural network) based model of Cherubini et al. [27], and models based on traffic rules [19]).

Table 1 provides an overview, for the same set of models reviewed above, of their current status with regards to validation. As can be seen, also in this respect there is considerable variation between models, both with regards to what scenarios the validation tests are done for (naturally a subset of the model scenario coverage listed in Figure 1), and what aspects of collision avoidance are being validated. Most but not all authors provide validation evidence comparing the collision avoidance behavior exhibited by the model with human behavior, e.g., in terms of response times, response magnitudes etc. A smaller majority provide some validation of collision frequencies, but only Roy-Singh et al. [12] provide some validation of collision severities.

Note that Table 1 only reports whether validation has been carried out, not to what extent the results indicate model validity, and how complete this validity should be considered to be. For example, the JAMA CCDM [1, 26] and FSM [2, 3] models have been subject to validation analyses both by the original authors, finding support for their models and in a separate paper, identifying limitations [28]. This type of cumulative science, where authors can test and build on each others’ models, is clearly desirable. For such activities to be possible, there is a need for open sharing of model code and data. As can be seen in Table 1, open code is available for a majority but not all of the models, and only Schumann et al. [8] and Wang et al. [13] share their validation data.

**Table 1.** Publicly reported validation analyses carried out for the models listed in Figure 1.

| Model | Publicly available model validation results | | | | Publicly available materials |
|---|---|---|---|---|---|
| | **Avoidance behaviour** | **Collision frequency** | **Collision severity** | **Scenario coverage** | |
| Wang et al. merging | Naturalistic data [13] | | - | Merging | Open code and data [13] |
| JAMA CCDM | Combination of naturalistic driving data, simulator data, and literature survey.* [1, 26], naturalistic data [28] | | - | Rear-end, cut-in, cut-out (occluded rear-end) | Open code [29] |
| Fuzzy Safety Driver Model (FSM) | Naturalistic data [2, 28] | | - | Rear-end, cut-in, cut-out | |
| BMW Stochastic Cognitive Model | Naturalistic data [4-6] | | - | Rear-end, cut-in | Open code [30] |
| Waymo NIEON | Naturalistic data [7] | - | - | Various | - |
| Waymo Reference Driver (ReD) | Simulator and naturalistic data [8] | Simulator data [8] | | Rear-end, head-on, intersection merge | Public research code and validation data [8] |
| Nuro model | - | Naturalistic data [12] | | Various | - |
| CogniBIT model | Naturalistic data [9-11] | Naturalistic data [9]** | - | Various | - |

*Lateral movement threshold, reaction time from perception to braking, and deceleration rate are determined with naturalistic driving data collected on Japanese highways, data measured in driving simulator experiment, and trained drivers’ data from the literature respectively.

** General collision frequency was validated using data from the Waymo Open Dataset (Waymo Open Sim Agents Challenge).

# 3 Validating CA-DBRMs

CA-DBRMs need to be validated before they can be applied in the safety assessment of any automated driving function. In the next subsection, we describe a number of general challenges related to CA-DBRM validation, which we think deserve focused research efforts in the near future. This is followed by a brief review of some specific methods that have been used to validate driving behavior models.

## 3.1 General considerations and challenges for model validation

As the literature review above shows, there is no clear consensus on what aspects of collision avoidance should be in focus in CA-DBRM validation. It may be desirable to validate CA-DBRMs on all three of avoidance behavior, collision frequency, and collision severity, and it is interesting to note that the current existing literature on CA-DBRMs does so when taken together, even if no individual model has been extensively validated across all three. Beyond agreeing on what high-level aspects of collision avoidance to focus on, there is also a need to agree, more specifically, on how to quantify model human-likeness, i.e., what metrics to use and what scoring methods to use to measure model-human deviation on these metrics.

There is also a lack of commonly agreed, openly available ground truth human behavior datasets suitable for CA-DBRM validation. Ideally, such datasets should

- include both human avoidance behaviour and crash outcome information, to allow testing models on both of these aspects,
- include both near-crashes and crashes, to allow comparing crash avoidance capabilities between human and model,
- include both naturalistic (real-world) data and controlled (e.g., driving simulator or test track) data since they complement each others’ strengths and weaknesses, and
- come from the targeted driver population, e.g., “careful and competent drivers” if that is what the CA-DBRM is intended to represent.

Finally, even if both of the two abovementioned challenges are addressed, this still does not answer the question of when a CA-DBRM should be considered to have achieved sufficient validity for some application, i.e., when is a CA-DBRM model “good enough”? To some extent, this question may be possible to address by considering the specific ADS test for which the CA-DBRM is to be used, if the model validation is done in such a way that model fidelity (the degree to which a model represents what it is intended to represent) can be assessed for the specific metrics used in the ADS test.

## 3.2 Specific model validation methods

In this subsection, we discuss some concrete existing approaches for validating driver performance models. These methods differ in the data they use and the aspects of the model they assess.

One common method used is hold-out validation, in which part of the dataset used for model parameterization is reserved for validation. This often focuses on individual model components rather than the integrated model as a whole. For example, Wei et al. [31] compare the distribution of a model’s reaction-time parameter with data from a driving simulator study. They also assess the complete model by testing how well its outputs fit data from new scenarios. Other validation measures include the coefficient of determination, which can indicate how well a regression fits real-world data. Wei et al. note that relatively few studies validate driver models against real-world data independent of that used for parameterization. One example of a study that does that is the validation of the Stochastic Cognitive Model by Fries et al. [4-6]. The authors compare model performance in cut-in scenarios with drone and accident data. Specifically, they examine the overlap between the region of the drone dataset in which no collisions were observed and the region in which the model predicts a zero probability of collision.

Wu et al. [32] describe an approach for assessing whether synthetically generated pre-crash scenarios are sufficiently similar to real ones. Their proposed method, the Bayesian Region of Practical Equivalence (ROPE), tests whether differences between two scenario sets are small enough to be considered practically irrelevant. The method requires a suitable comparison metric and a predefined range of negligible differences. If the 95% interval of the posterior distribution of the difference lies within that range, the datasets are considered equivalent. This approach could also be applied to compare human driver behavior with behavior generated by a model under similar initial conditions.

Finally, related to the last point in the previous subsection, the appropriate validation strategy also depends on the model’s intended use. Mattas et al. [2] argue that models used to define safety requirements for automated vehicles do not necessarily need to reproduce human behavior in its entirety, particularly when sufficient data for such an assessment is unavailable. Rather, a main focus of the assessment is whether a model correctly classifies scenarios as avoidable or unavoidable. This suggests that a valid DBRM should be able to prevent collisions in scenarios where collisions are preventable by humans. Thus, two complementary objectives can be distinguished, behavior-based validation, which examines whether modelled behavior resembles that of real human drivers, and purpose-based validation, which assesses whether the model is sufficient for its intended role, in this case to determine whether collisions are preventable in a given set of scenarios.

# 4 Using DBRMs for ADS safety assessment

In this section, we discuss how CA-DBRMs can be used in ADS safety assessment. At a high level, CA-DBRMs can be seen as helping translate high-level safety expectations into concrete behavioral benchmarks, providing a shared language across stakeholders on scenario difficulty and preventability, allowing results from ADS vs. CA-DBRM comparisons to be used as evidence in a safety-case argumentation. The next sub-section addresses the current role of CA-DBRMs in ADS regulation, which is followed by a discussion on how CA-DBRMs can be used to operationalize boundaries for preventable crashes in scenario-based testing.

## 4.1 The role of DBRMs in ADS regulation

Both regulatory and standards frameworks have converged on an overall goal and requirement for ADS regulation to deliver an "absence of unreasonable risk" for an ADS deployment [33-34]. This framework has taken increasing hold, most significantly in the recently published ADS Global Technical Regulation (GTR) from UNECE, which will go into force in 2027 and impact the regulatory framework in most of the world [35]. This regulation links the absence of unreasonable risk to the performance of a careful and competent (C&C) driver, specifically stating that “this Regulation requires the ADS to deliver a level of safety in mixed traffic at least equivalent to that of a competent and careful human driver” [35].

The word “equivalent” in the UNECE regulation implies the need for a methodology to make this determination. Traditionally, three types of methodologies for ADS safety assessment have been distinguished [3, 36]:

- *Process-based* - the manufacturer shows best practices and standards were applied. This can be through implementation of a Safety Management System and related audits, implementation of industry standards, including that of an overall safety case.
- *Measurement-based* - measurement of leading and lagging KPIs of the ADS in operation, for example the growing body of evidence related to retrospective ADS safety assessment [37-40]
- *Threshold-based*: Compliance against a performance benchmark.

The application of CA-DBRMs can be considered as a form of threshold-based assessment [3], where the key role of the CA-DBRM is to set the criterion for whether a reasonably foreseeable crash and/or injury is considered preventable [1, 3]. How this can be achieved more concretely is discussed in the next subsection below.

DBRMs in general can thus be seen as an executable interpretation of the C&C requirement — it converts a high-level legal requirement into a boundary in scenario-parameter space that an ADS can be tested against. Reasons for the current regulatory focus on *collision avoidance* DBRMs include that collision avoidance is a more restricted behavioral domain than driving in general, the existence of human reference data and the applicability of existing research motivating and expanding these models.

UN R157 for Automated Lane Keeping Systems (ALKS, [25]) was the first regulation to make explicit use of CA-DBRMs, originally using the JAMA CCDM model [1, 26] and later incorporating the Fuzzy Safety Model [2, 3]. Since then, a number of regulations in various stages of development have referenced the C&C driver concept, some of which have leveraged DBRMs. A representative overview is provided in Table 2 below.

**Table 2.** Overview of recent regulations, guidelines and standards using varying, individual concepts and notions of a careful and competent driver and associated DBRMs

| Regulation | How Driver Model is Used | Status |
| --- | --- | --- |
| UN R157 ALKS (L3 highway-only system) [25] | Explicit use of the JAMA CCDM [1, 26] and FSM [2, 3] CA-DBRMs for scenario classification. | In force |
| EU 2022/1426 (L4 systems for small-series only) | Incorporates UN R157 [25] by reference; also leverages a basic kinematic responder model and statistical references. | In force |
| UN GTR No. 26 — Automated Driving Systems (any L3/L4/L5 system, unlimited series) [35] | C&C defines the targeted safety level; demonstration is not specified with a specific model, but through the manufacturer’s safety case. | Will go into force in 2027 |
| JAMA Framework 4.0 [26] | C&C is translated to requirements on foreseeable and preventable crashes. Previous studies synthesized into a CA-DBRM, similar to the model used in R157 [25], but applied to a broader set of scenarios. The model described in [26] is similar to that later outlined in [1]. | In force / ongoing |
| China GB 44721-2026 [41] | C&C-equivalent benchmark. | Mandatory for new type approvals in 2027 |
| UK AV Act 2024 [42] | C&C as statutory threshold; a specific DBRM is not specified and is left to Statement of Safety Principles and alignment with UN GTR (Automated Vehicle Act 2024). | Secondary legislation pending |
| US (NHTSA) | No type approval or C&C reference; DBRMs identified as a potential subject for research. | Research only |
| Standards | ISO 34502 [43] (references R157 CCDM model), IEEE 2846 [18] (assumptions of other road users in safety-related models), UL 4600 / ISO TS 5083 (models as safety-case evidence). SAE J3330 [24], currently under development, aims to define a shared language for DBRMs. | Published / in development |

It should be noted that the notion of a driving behavior reference model is not completely novel in regulatory contexts. Consumer testing of ADAS systems (older NCAP tests) develop test suites based on assumptions about human response times and braking patterns. While NCAP scoring remains prescriptive and model-free, this may evolve in future iterations of the test [45-46].

To summarize, global regulatory developments for ADS are converging towards a broad adoption of a C&C-based safety standard, but do not generally specify how the level of safety equivalent to a C&C human driver should be operationalized in terms of concrete models or benchmarks. At the same time, as reviewed above, a variety of DBRMs have been developed, both by industry and academia, where the main focus is on collision avoidance modeling (i.e., CA-DBRMs). However, there is yet little consensus on exactly how these models could be used to operationalize a C&C driver in the regulatory context, underscoring the importance of further development and consensus building in this area.

## 4.2 The role of CA-DBRMs in defining reasonably foreseeable and preventable crashes

While, as discussed in the previous section, there is a lack of consensus on how to precisely operationalize the level of safety of a C&C human driver, there is a growing convergence towards the idea that a key role of CA-DBRMs is to operationally define to what extent crashes (or injuries) are considered *preventable* in a given set of *reasonably foreseeable* conflict scenarios [1, 3, 47, 48, 49]..

The term “reasonably foreseeable” is defined in the IEEE p2846 standard [18] as “technically possible and with a credible or measurable rate of occurrence”. In IEEE p2846, this concept primarily refers to the behavior of other road users in a scenario, but it can, in principle, be applied to any scenario features. The identification of reasonably foreseeable scenarios in a given Operational Design Domain (ODD) can, for example, be informed by statistical analysis of real-world driving data [48-51]. However, there is no commonly agreed objective criterion defining what makes a scenario reasonably foreseeable. Scenario generation for ADS evaluation is a very active field of research, which, however, is outside the scope of this chapter (see e.g., [27] for a recent review).

Preventability is generally not defined in terms of absolute physical avoidability but rather as whether a crash, conflict, or injury level could have been avoided by a given benchmark, for example a quantitatively defined C&C (or skilled and attentive) human driver, or an ADS adhering to bounded kinematic safety envelopes [26, 49]. Thus, in this context, the key role of CA-DBRMs is to operationalize this benchmark. As outlined in Kitajima et al. [1], preventable boundaries for a given logical scenario can be obtained by systematically simulating a CA-DBRM, designed to operationalize a C&C driver, across ranges of scenario parameters and observing the scenario outcome (e.g., a crash or a given level of crash injury severity). Alternatively, Monte Carlo simulation methods can be used to estimate outcome probabilities for the CA-DBRM when run on different scenario parameter combinations [49]. In a similar vein, CA-DBRMs can also be used to optimize the selection of reasonably foreseeable scenarios to focus testing on scenarios with parameters near the preventable boundary, i.e., excluding scenarios where collisions are either easily preventable or completely unpreventable from the testing [48]. Figure 2 illustrates the relationship between foreseeability and preventability. Based on this framing, scenario-based testing should focus on the upper-left quadrant of reasonably foreseeable and preventable scenarios, where preventability can be operationalized CA-DBRMs.

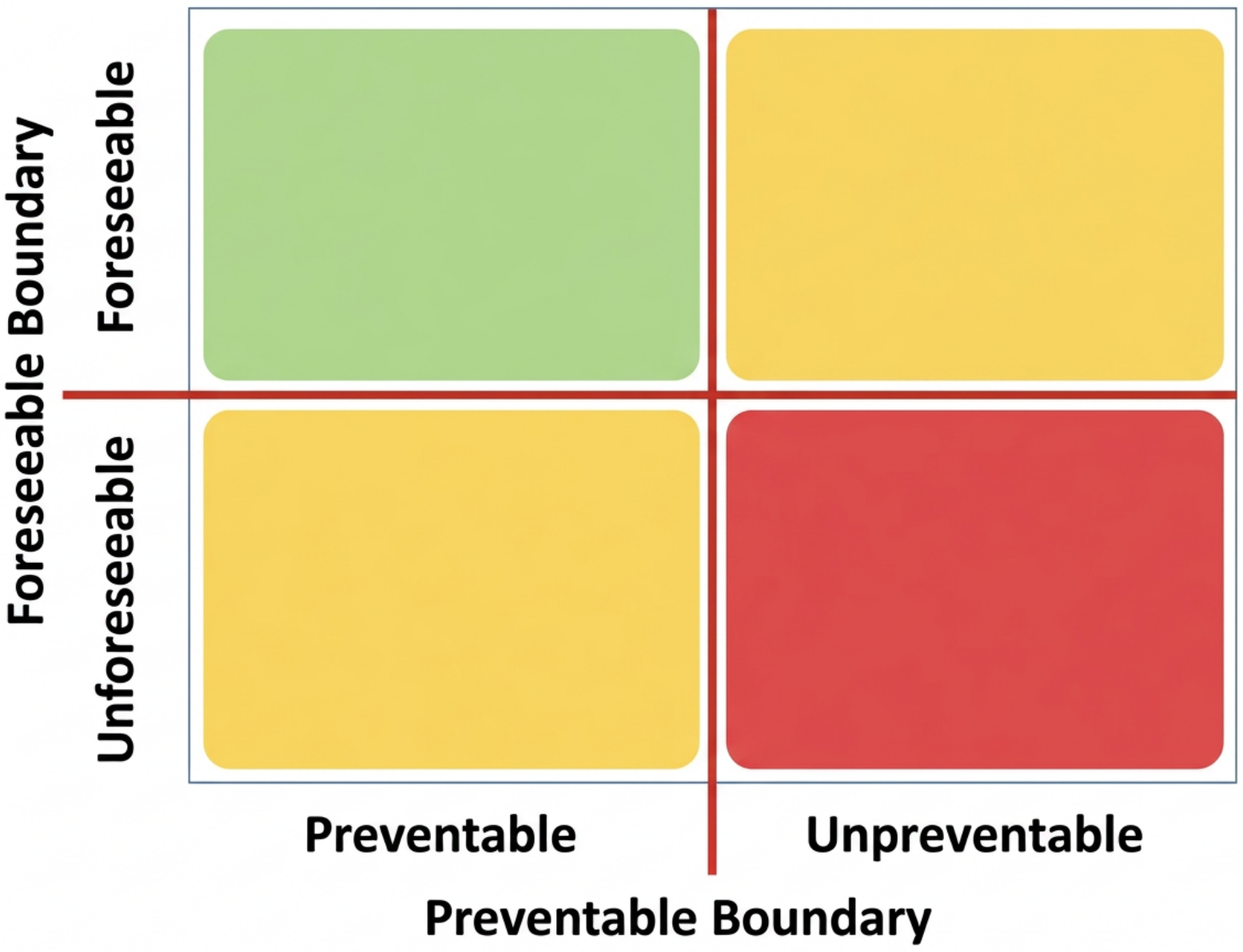

**Figure 2.** Illustration of the relationship between foreseeability and preventability, where the latter can be operationalized by CA-DBRMs (adapted from [26])

## 5 What’s next? Future opportunities and challenges

We conclude by discussing some key opportunities and challenges in using CA-DBRMs for ADS safety evaluation. First, it should be emphasized that CA-DBRMs only address one specific aspect of ADS behavior evaluation, namely collision avoidance, and leave out many other key behavioral competencies. These include, but are not limited to, the ability to anticipate traffic conflicts and avoid them in the first place (conflict avoidance), detecting and acting upon anomalies in the traffic scene, dealing with specific abnormal traffic situations and conditions (e.g., accident scenes, extreme weather etc.), complying with road rules etc. Some of these aspects could potentially be addressed by the more versatile CA-DBRMs reviewed above (e.g., cogniBIT [9-11], SCM [4-6] and Waymo ReD [8]). Moreover, DBRMs not specifically primarily focused on collision avoidance such as safety envelopes [15-18] could be used to define requirements for defensive driving (proactive caution) behavior, while other behavioral competencies may require different safety evaluation methodologies altogether.

Nevertheless, it is clear that CA-DBRMs hold great promise for operationalizing important aspects of “the safety level of a C&C human driver” in terms of preventable boundaries for collision avoidance scenarios, both as part of company-internal safety evaluation frameworks and ADS regulation. However, the field is still in a relatively nascent state, and there are several open issues and key challenges that need to be addressed, as further outlined below:

*1. Benchmark definition:* What level of human performance should be represented by a CA-DBRM? While the C&C standard in the UNECE Regulation represents a general expectation that CA-DBRMs should represent above average (e.g., skilled and attentive [26]) rather than, for example, “average” drivers, it remains unclear how such constructs are best operationalized in computational models. For example, should the CA-DBRM represent a hypothetical “ideal” driver that is consistently attentive and never makes mistakes (which implies a higher performance bar than an actual C&C human driver)? Or should the model provide a more realistic representation of a careful and competent human driver with occasional (but rare) lapses in attention and decision-making and control? Another question is whether the CA-DBRM should represent multiple performance levels (e.g., [48]) and, if so, how these levels should be operationalized in terms of underlying behavioral and cognitive mechanisms.

*2. Data traceability & transparency:* Developing and validating CA-DBRMs entails substantial data curation, which has to be properly documented to ensure models can be used the way they were intended to. This includes identifying the source datasets, assumptions, and filtering choices that lead to the CA-DBRMs calibration to promote transparent usage.

*3. Scope of applicability:* How can it be objectively determined where (e.g., in which types of scenarios) a given CA-DBRM is applicable and valid, and where it should not be used?

*4. Behavioral completeness:* Does the CA-DBRM cover all relevant aspects of collision avoidance (e.g., braking, steering, mitigation, and interaction)? What level of model fidelity is needed to properly represent human collision avoidance performance in ADS testing. For example, does the model need to implement closed-loop control (i.e., online replanning of its actions as the scenario evolves) or is open-loop (“ballistic”) control sufficient? To what extent does the model need to account for uncertainty in the future behavior of other road users, or condition its own behavior on the expected responses of other agents? More generally, if a model is demonstrated to reproduce the collision / injury outcomes (preventable boundaries) of C&C human drivers, what degree of behavioral similarity is required for the model to be considered valid?

*5. Interpretability:* As reviewed above, almost all CA-DBRMs developed to date are mechanistic (“white box”), meaning that they rely on explicit behavioral/cognitive mechanisms that are semantically interpretable. However, this high degree of interpretability may lead to challenges for the model to generalize across a wide range of scenarios. On the other hand, data-driven models (e.g., based on large-scale neural networks) have recently demonstrated strong generalizability across scenarios and driving contexts, but they are typically “black boxes”, with limited interpretability of internal mechanisms. This leads to the currently open question of what degree of mechanistic interpretability is deemed sufficient for CA-DBRMs to be used in ADS evaluation.

*6. Validation and acceptance:* How can it be determined that a CA-DBRM is “good enough” to support regulatory decision-making? This question was already touched upon above in the “Validating CA-DBRMs” section above, along with a number of more specific model validation challenges and methods, in particular what aspects of collision avoidance performance models should be validated on, how human-likeness could be scored, and how to obtain and curate human collision avoidance behavior ground truth data. In general, it is clear that standardized methods for model validation is a key prerequisite for wide-scale deployment of CA-DBRMs, and an area that demands significant focused research efforts.

To conclude, CA-DBRMs, and DBRMs in general, is a relatively new research field but, at the same time, of key importance for ADS safety evaluation and regulation. Although some recent convergence can be seen, for example on how CA-DBRMs can be used to define preventable boundaries in collision avoidance testing, there is still significant diversity in modeling approaches and a lack of consensus on key concepts. Thus, focused research efforts as well as consensus-building initiatives like the 2026 ATS CA-DBRM breakout session (which formed the basis for the present chapter) and the ongoing work on the SAE J3330 recommended practice [24] are of key importance for moving the DBRM field forward toward a more mature state.